\documentclass[10pt,twocolumn,letterpaper]{article}
\usepackage[pagenumbers]{cvpr}
\usepackage{times,graphicx,amsmath,amssymb,booktabs,multirow,xcolor}
\definecolor{cvprblue}{rgb}{0.21,0.49,0.74}
\usepackage[pagebackref,breaklinks,colorlinks,allcolors=cvprblue]{hyperref}
\definecolor{resultred}{rgb}{0.75,0.05,0.05}
\newcommand{\best}[1]{\textcolor{resultred}{\textbf{#1}}}
\newcommand{\second}[1]{\underline{#1}}

\newcommand{\relu}{\operatorname{ReLU}}

\makeatletter
\@ifpackageloaded{lineno}{%
  \def\@LN@makecol{%
    \@LN@orig@makecol
    \setbox\@outputbox\vbox{%
      \boxmaxdepth\@maxdepth
      \protected@write\@auxout{}{%
        \string\@LN@col{\if@firstcolumn1\else2\fi}%
      }%
      \unvbox\@outputbox
    }%
  }%
}{}
\makeatother

\title{Unified Physical-Digital Face Security across Lossy Channels}
\author{
    Wenbo Xu\textsuperscript{1},
    Ziqi Sheng\textsuperscript{1,2},
    Wei Lu\textsuperscript{1,\ensuremath{\dagger}},
    Xiangyang Luo\textsuperscript{3}\\[3pt]
    \textsuperscript{1}MoE Key Laboratory of Information Technology, School of Computer Science and Engineering, \\Sun Yat-sen University\\
     \textsuperscript{2}State Key Laboratory of Internet of Things for Smart City, University of Macau\\
    \textsuperscript{3}State Key Laboratory of Mathematical Engineering and Advanced Computing\\[3pt]
    {\small \textsuperscript{\ensuremath{\dagger}}Corresponding author}
}
\begin{document}
\maketitle

\begin{abstract}
Practical facial authentication requires a single unified detector that generalizes across digital manipulations and physical presentation attacks while surviving lossy transmission channels. However, naive unification exposes two structural bottlenecks: (1)~\textbf{cross-task evidence suppression} in joint training, where missing physical spoofing textures on digital or diffusion forgeries cause the physical branch to output negative residuals that cancel positive forgery evidence; and (2)~\textbf{asymmetric probe sensitivity} under lossy channels, where low-pass compression probes (e.g., JPEG) benefit physical anti-spoofing via denoising but harm clean deepfake detection by erasing subtle synthesis traces, while learned view-fusion gates fail due to strong collinearity between backbone features and the primary classification logit.
To resolve both bottlenecks without test-time priors, we propose \textbf{NOVA} (\textbf{N}on-negative \textbf{O}rthogonal \textbf{V}iew-\textbf{A}daptive framework) for unified physical--digital face security across lossy channels.
First, \textbf{Cross-Task Evidence Aggregation} aligns task-specific heads using shared genuine references from both sources to suppress cross-task false positives. 
We retain positive physical residuals and bound negative digital residuals, preventing missing physical cues from suppressing digital forgery evidence.
Second, \textbf{Score-Orthogonal View Routing} projects backbone features onto the subspace orthogonal to the primary logit via Singular Value Decomposition (SVD). Free from initial prediction bias, lightweight observers reliably sense channel degradations and task distributions. This allows the router to adaptively assign noisy or physical inputs to a debiased compression probe, while preserving clean digital inputs with a horizontal flip.
Extensive evaluations across 11 benchmarks, 10 channel conditions, and multiple vision backbones validate the effectiveness of \textbf{NOVA}.
\end{abstract}

\section{Introduction}

\begin{figure*}[t]
    \centering
    \includegraphics[width=\textwidth]{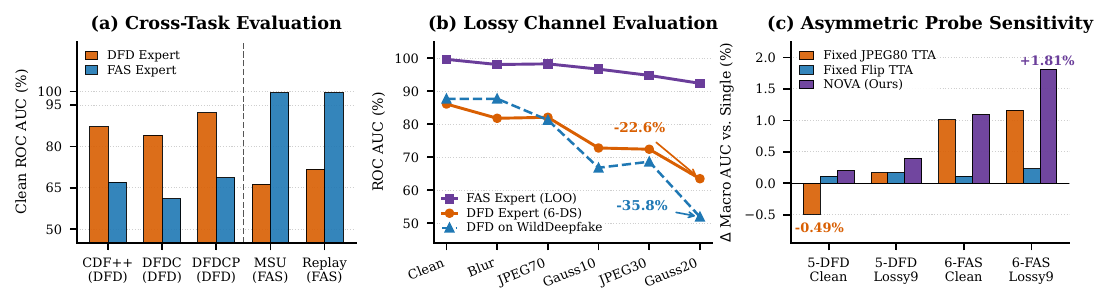}
    \vspace{-16pt}
    \caption{\textbf{Empirical motivation for unified face security across lossy channels.}
    \textbf{(a)~Cross-Task Evaluation:} Clean ROC AUC of the official FF++-trained DFD expert and MCIO-trained FAS expert~\cite{wang2025fsvfm} evaluated across digital deepfake benchmarks (\texttt{CDF++}, \texttt{DFDC}, \texttt{DFDCP}) and physical spoofing benchmarks (\texttt{MSU}, \texttt{Replay}).
    \textbf{(b)~Lossy Channel Evaluation:} ROC AUC trajectories of the DFD expert (6-dataset macro mean and \texttt{WildDeepfake}) and FAS expert (6-dataset macro mean) when test inputs undergo progressive blur, JPEG compression, and Gaussian sensor noise.
    \textbf{(c)~Asymmetric Probe Sensitivity:} Macro AUC change ($\Delta$AUC) relative to single-view inference on a unified FS-VFM backbone across 5 DFD and 6 FAS benchmarks (under clean inputs and 9 lossy conditions) when applying fixed $\mathrm{JPEG}_{80}$ TTA, fixed horizontal flip TTA, and our \textbf{NOVA} framework. Detailed experimental protocols are provided in the Supplementary Material.}
    \label{fig:motivation}
    \vspace{-6pt}
\end{figure*}

In open-world facial authentication, an incoming capture may be a genuine face, a digital manipulation (e.g., deepfakes~\cite{rossler2019ffpp,dolhansky2020dfdc,zi2020wilddeepfake} or diffusion synthesis~\cite{song2023dff,cheng2024diff, xu2026humanforge}), or a physical presentation attack (e.g., print, replay, or mask spoofing~\cite{zhang2020celeba,zhang2012casia,wen2015msu,chingovska2012replay,boulkenafet2017oulu,liu2022siwmv2}). Before reaching the detector, images routinely undergo lossy transmission degradations---such as JPEG compression, sensor noise, optical blur, and resampling---without metadata indicating the attack task or channel state. Practical security thus requires a single unified detector that generalizes across both digital and physical tasks while surviving lossy channels.

Recent self-supervised face security foundation models, such as FSFM~\cite{wang2025fsfm} and FS-VFM~\cite{wang2025fsvfm}, learn transferable representations when fine-tuned separately for Deepfake Detection (DFD) or Face Anti-Spoofing (FAS). However, deploying separate task-specific experts is infeasible in practice. As shown in Figure~\ref{fig:motivation}(a), single-task experts suffer severe cross-task failure when exposed to the complementary attack task, as representations tuned for one forensic task fail to recognize artifacts of the other. Simultaneously, Figure~\ref{fig:motivation}(b) shows that existing experts degrade sharply as channel distortions intensify, with DFD generalization collapsing under high-frequency sensor noise and heavy compression. While training a unified detector across pooled digital and physical sources with channel augmentations~\cite{fang2024unified,xie2025suede,wang2025fsvfm} is a natural solution, naive unification exposes two fundamental scientific challenges.

\paragraph{Challenge 1: Cross-Task Evidence Suppression in Joint Training.}
Jointly fine-tuning a shared backbone on pooled digital and physical datasets consistently degrades both DFD and FAS generalization compared to single-task experts trained with matched task exposure. We trace this negative transfer to the coupling of artifact heterogeneity~\cite{du2026sica} and classifier asymmetry~\cite{yan2025effort} at the decision layer. Because DFD relies on localized blending or generative traces whereas FAS relies on global surface and re-imaging distortions~\cite{du2026sica}, binary discriminators overfit seen task-specific cues and map any input lacking those cues to the bona fide pole~\cite{yan2025effort}. When combined via a scalar head or signed Mixture-of-Experts (MoE) residual gate~\cite{xie2025suede}, presenting a digital or diffusion forgery without physical screen/print textures causes the physical branch to output a strongly negative residual. This negative response directly counteracts positive digital forgery evidence, inducing \textbf{cross-task evidence suppression}. Moreover, distinct acquisition characteristics between digital and physical genuine corpora induce cross-task false positives when task heads are fitted on a single source.

\paragraph{Challenge 2: Asymmetric Probe Sensitivity under Lossy Channels.}
Under unknown channel degradations, evaluating a secondary test-time probe reveals an opposite spectral sensitivity between DFD and FAS, as shown in Figure~\ref{fig:motivation}(c). A low-pass compression probe (e.g., JPEG) consistently improves FAS by reducing sensor noise and exciting secondary quantization artifacts on physical replays, yet degrades clean DFD by erasing fragile high-frequency synthesis traces in the central face. Conversely, a geometric horizontal flip preserves clean DFD details but offers minimal denoising on degraded FAS inputs. Moreover, training a feature-based gating network to dynamically weight these views fails to surpass naive averaging: because the dominant feature directions of the backbone are heavily correlated with the primary classification logit, pointwise supervision biases the gate to merely echo the initial prediction rather than sensing channel degradation, turning systematic probe offsets into ranking noise.

To address both challenges, we propose \textbf{NOVA} (\textbf{N}on-negative \textbf{O}rthogonal \textbf{V}iew-\textbf{A}daptive framework) for unified physical--digital face security across lossy channels. Specifically, \textbf{NOVA} introduces two closed-form mechanisms atop a jointly adapted encoder: \textbf{(i)~Cross-Task Evidence Aggregation} and \textbf{(ii)~Score-Orthogonal View Routing}. First, to prevent cross-task evidence suppression, we train digital and physical linear heads using genuine faces pooled from both sources as shared negative samples. This shared negative set suppresses cross-task false positives. When combining the two heads, we restrict physical spoofing increments to be non-negative and apply a lower bound to digital increments. Consequently, missing physical spoofing cues can never cancel out positive digital or diffusion forgery evidence. Second, to resolve asymmetric probe sensitivity under a two-view budget, we use Singular Value Decomposition (SVD) in the first pass to project backbone features onto the subspace orthogonal to the primary classification logit. Because these projected features are decoupled from the initial prediction, lightweight observers can reliably sense channel degradations and task distributions. The router then sends noisy or physical inputs to a debiased compression probe, while sending clean digital inputs to a fidelity-preserving horizontal flip. Our main contributions are threefold:
\begin{itemize}
    \item We identify and formalize two structural bottlenecks in unified face security: \textbf{cross-task evidence suppression} in joint physical--digital training, and \textbf{asymmetric probe sensitivity} coupled with prediction-biased gating under lossy channels.
    \item We propose \textbf{NOVA}, a unified framework that integrates \textbf{cross-task evidence aggregation} and \textbf{score-orthogonal view routing} without requiring test-time task or channel priors.
    \item Extensive evaluations across 11 benchmarks, 10 channel conditions, and multiple vision foundation backbones demonstrate that \textbf{NOVA} substantially recovers cross-task joint training degradation and consistently outperforms state-of-the-art methods under lossy channels.
\end{itemize}
\section{Related Work}

\paragraph{Face Security Foundation Models.}
Face security research has traditionally evolved along two separate tracks: Deepfake Detection (DFD) and Face Anti-Spoofing (FAS). In DFD, prior methods improve cross-dataset generalization by mining spatial--frequency anomalies~\cite{qian2020f3net,cao2022recce,10.1145/3767308.3835666, xu2025multimodal}, synthesizing self-blended facial boundaries~\cite{shiohara2022sbi}, or incorporating vision--language guidance~\cite{vlffd2025}. In FAS, domain generalization approaches align feature distributions across capture devices via single-side adversarial learning~\cite{jia2020ssdg} or domain-invariant manifolds~\cite{sun2023sa_fas}. Recently, self-supervised face security foundation models, notably FSFM~\cite{wang2025fsfm} and FS-VFM~\cite{wang2025fsvfm}, have shown that pre-training Vision Transformers on large-scale unlabeled real faces yields transferable facial representations. However, these foundation models still rely on fine-tuning separate task-specific experts for DFD and FAS. When deployed without task priors, such single-task experts suffer severe cross-task failure and degrade sharply under lossy transmission channels.

\paragraph{Unified Physical--Digital Detection.}
Unifying physical presentation attacks and digital facial manipulations into a single model remains challenging due to severe cross-task interference. Fang~\etal~\cite{fang2024unified} established unified physical--digital benchmarks using vision--language prompts, while SUEDE~\cite{xie2025suede} introduced shared and routed Mixture-of-Experts (MoE) adapters. In broader image forensics, SICA~\cite{du2026sica} identified the artifact heterogeneity phenomenon, showing that incompatible forensic cues across tasks collapse into a suboptimal compromise subspace during joint fine-tuning. Concurrently, Effort~\cite{yan2025effort} revealed the classifier asymmetry phenomenon, where binary detectors overfit seen attack patterns and map inputs lacking those patterns toward the bona fide pole. While SICA~\cite{du2026sica} and Effort~\cite{yan2025effort} address backbone adaptation during training, we show that heterogeneity and asymmetry interact at the decision layer to cause \textbf{cross-task evidence suppression}. Specifically, in a scalar head or signed MoE gate~\cite{xie2025suede}, missing physical spoofing textures on digital or diffusion forgeries produce negative residuals that cancel positive forgery evidence. Our \textbf{Cross-Task Evidence Aggregation} resolves this suppression via shared genuine anchoring and asymmetric non-negative fusion.

\paragraph{Channel Robustness and Test-Time Probing.}
Real-world transmission channels routinely corrupt forensic traces through compression, sensor noise, and blur. Existing test-time adaptation methods, such as TTDG-V~\cite{ttdgv2024}, adapt normalization statistics or average fixed multi-view augmentations at inference. However, we observe that DFD and FAS exhibit \textbf{asymmetric probe sensitivity}: low-pass compression probes (e.g., JPEG) benefit FAS via denoising and secondary quantization cues, yet harm clean DFD by erasing subtle synthesis traces. Meanwhile, learning a feature-based gate to fuse multiple views fails due to prediction shortcuts. Prior works mitigate training-time shortcuts by freezing foundation encoders~\cite{ojha2023univfd,radford2021clip,zheng2022farl,oquab2023dinov2,tschannen2025siglip2} or constraining weight updates to the SVD orthogonal complement of principal semantic axes~\cite{yan2025effort,du2026sica}. We extend SVD orthogonal subspace decomposition from training-time weight space to \emph{test-time feature routing}. By projecting features onto the subspace orthogonal to the primary logit, our \textbf{Score-Orthogonal View Routing} eliminates initial prediction bias and adaptively routes each input to its optimal counterview.
\section{Method}
\begin{figure*}[t]
    \centering
    \includegraphics[width=\textwidth]{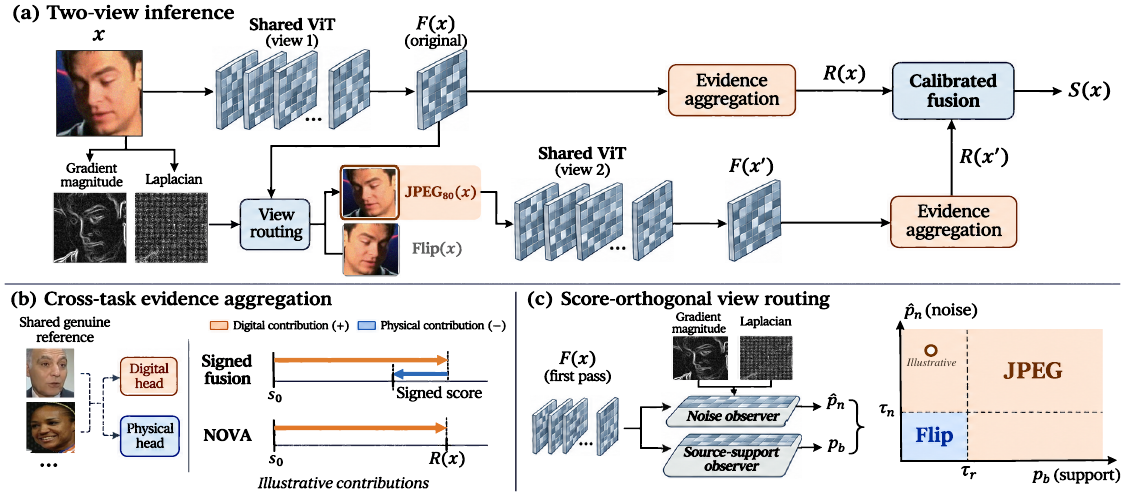}
    \caption{\textbf{Overview of NOVA.}
    \textbf{(a)} NOVA combines evidence from the input and one adaptively selected second view.
    \textbf{(b)} Cross-task evidence aggregation uses a shared genuine reference to align and combine digital and physical attack evidence.
    \textbf{(c)} Score-orthogonal view routing uses noise and source-support cues to select JPEG recompression or horizontal flipping before the second encoder pass. Face images and feature visualizations are illustrative.}
    \label{fig:overview}
    \vspace{-6pt}
\end{figure*}

\subsection{Problem Formulation}
We consider binary face security detection with $y=0$ for genuine faces and $y=1$ for digital manipulations or physical presentation attacks. Training uses pooled sources $\mathcal{D}_{\mathrm{tr}}=\mathcal{D}_d\cup\mathcal{D}_p$, where $\mathcal{D}_d$ and $\mathcal{D}_p$ denote digital and physical source datasets, respectively, each containing genuine and attack samples. For an input image $x$, a jointly fine-tuned encoder $f_\theta$ extracts features $z=f_\theta(x)$, and a base classifier produces an attack logit $s_0(z)$, with higher values indicating stronger attack predictions. At test time, neither task identity nor channel condition is known. This setting requires both aggregating heterogeneous task evidence and selecting useful views under unknown channel conditions.

Under this setting, task-specific heads capture heterogeneous attack cues~\cite{du2026sica} but may assign negative responses to attacks lacking their learned artifacts~\cite{yan2025effort}. Let $s_d(z)$ and $s_p(z)$ denote digital and physical head logits, respectively, with residuals $\Delta s_k(z)=s_k(z)-s_0(z)$ for $k\in\{d,p\}$. Signed fusion~\cite{xie2025suede} combines these residuals using non-negative gating weights $w_d(z)$ and $w_p(z)$:
\begin{equation}
    s_{\mathrm{signed}}(x)=s_0(z)+w_d(z)\,\Delta s_d(z)+w_p(z)\,\Delta s_p(z). \label{eq:signed}
\end{equation}
For a digital forgery without physical spoofing cues, $\Delta s_p(z)<0$ can cancel positive digital evidence whenever $w_p(z)>0$ (Figure~\ref{fig:overview}(b)). 
Heads fitted only on their own sources may also misclassify cross-source genuine faces because of acquisition differences. Aggregation must therefore control both negative cross-task contributions and cross-source genuine false positives.

Beyond aggregating task evidence, channel degradation makes the choice of a secondary view consequential. JPEG compression benefits FAS through denoising but can erase clean DFD traces, whereas horizontal flipping preserves image detail (Figure~\ref{fig:motivation}(c)). However, a feature-based gate can exploit correlations with the base logit to reproduce the initial prediction rather than identify useful probes. Compression also introduces a systematic score shift; when fusion weights vary across inputs, this shift creates sample-dependent offsets that can perturb rankings. These challenges motivate the following cross-task evidence aggregation and score-orthogonal view routing mechanisms.

\subsection{Cross-Task Evidence Aggregation}
Cross-task evidence aggregation combines digital and physical attack cues into a single score while preventing the absence of physical spoofing cues from weakening evidence of digital forgery. We first fit two task-specific heads on the frozen encoder features. Each head learns from attacks in its own source, while both use genuine faces pooled from the two sources as a shared reference~\cite{jia2020ssdg,wang2025fsvfm}. This exposes each head to variation in how genuine faces are acquired across sources, reducing the incentive to treat source-specific appearance as evidence of an attack. During ridge regression, we give equal total weight to attacks from the head's own source, genuine faces from that source, and genuine faces from the other source.

To measure how much attack evidence each head adds to the base prediction, we express both head scores relative to the base logit $s_0$. Although the heads share genuine training samples, their raw responses can differ in scale and baseline. These differences would enter the residual and affect how much each head contributes to the fused score. We therefore align each raw response $\ell_k(z)$ through the affine transformation $s_k(z)=a_k\ell_k(z)+b_k$. On source $k$, $a_k$ matches the standard deviation of the aligned score to that of $s_0$. The offset $b_k$ sets the mean aligned score on genuine faces from source $k$ to a common reference, the mean base logit on digital-source genuine faces. Both coefficients are estimated from source data.

Alignment makes the two residuals comparable, but a negative residual can still arise when an attack lacks the cues specific to one head. Under signed fusion (Eq.~\eqref{eq:signed}), that response can offset attack evidence from the other head. We therefore apply a correction function $\phi_k$ to each residual before aggregation (Figure~\ref{fig:overview}(b)). The single-view score is
\begin{equation}
    R(x)=s_0(z)+\sum_{k\in\{d,p\}}\alpha_k\,\phi_k\bigl(\Delta s_k(z)\bigr),
    \label{eq:nova_r}
\end{equation}
where $\phi_k$ controls the sign and magnitude of the contribution from head $k$, and $\alpha_k\geq0$ sets its weight. In the evaluated NOVA configuration, we clip the digital residual to $[-c_-,c_+]$ and retain the positive part of the physical residual. Table~\ref{tab:ablation} compares this choice with retaining the positive part of both residuals.

\subsection{Score-Orthogonal View Routing}
Score-orthogonal view routing is motivated by test-time augmentation (TTA), which combines predictions across transformed views of an input~\cite{krizhevsky2012imagenet,shanmugam2021better}. For unified face security, a second view can provide a complementary detector response to forensic cues already present in the original image. We study two transformations with distinct effects on these cues. JPEG recompression alters fine-scale texture through quantization, whereas horizontal flipping changes spatial arrangement while preserving local texture up to reflection. As Figure~\ref{fig:motivation}(c) shows, recompression can improve physical attack detection under noise but reduce clean deepfake detection performance, while flipping preserves clean deepfake performance with smaller gains on noisy inputs. These observations motivate selecting the second view from first-pass features and correcting the score shift when JPEG is selected. Which other transformations yield complementary evidence under the same two-view budget remains an open question.

To select a second view from the original image, the router needs features that retain information about noise and acquisition conditions. The encoder features also carry the base attack logit, which a gate can exploit as a shortcut when choosing a view. We therefore fit two projection bases offline on source data. For the noise observer, we first fit a linear map from the standardized principal features $\tilde z$ to two responses: the base logit and its change under JPEG recompression. We then apply SVD to the fitted map to obtain a basis for the corresponding feature directions. For the support observer, we apply SVD to a matrix formed from the attack--genuine mean feature difference within each task and the feature vector of covariances with the base logit on the digital source. At inference, each observer uses its own orthonormal basis $U$ to project the same first-pass features,
\begin{equation}
    z_\perp=P_\perp\tilde z,\qquad P_\perp=I-UU^\top,
    \label{eq:orth}
\end{equation}
where $I$ is the identity matrix. The JPEG score changes used to fit the noise basis are computed offline.

Both observers compute their scores before the second encoder pass. The noise observer combines its projected features with image-gradient and Laplacian statistics. A regressor fitted on source augmentations yields the clipped noise score $\hat p_n(x)\in[0,1]$. The support observer produces a linear score $p_b(x)$ fitted using genuine faces from the digital and physical sources. Higher values favor the physical source. The router selects JPEG recompression if $\hat p_n(x)\geq\tau_n$ or $p_b(x)>\tau_r$, where $\tau_r$ is a high quantile of $p_b$ on digital-source genuine faces. Otherwise, it selects horizontal flipping. The encoder then evaluates only the selected view $x'$ (Figure~\ref{fig:overview}(c)).

JPEG recompression can shift the attack score systematically. When two inputs have similar first-pass scores but only one takes the JPEG route, this shift can change their relative ranking. We estimate the mean JPEG-induced shift from base-classifier scores on source data and subtract the corresponding offset $\delta$ from the selected view's aggregated score $R(x')$. With fusion weight $\eta$, the final attack score is
\begin{equation}
\begin{aligned}
    S(x)={}&(1-\eta)R(x)+\eta\bigl(R(x')-\delta\bigr)\\
           &+\gamma\max\bigl(0,p_b(x)-\tau_b\bigr),
\end{aligned}
\label{eq:nova}
\end{equation}
where inputs meeting the noise threshold use $(\eta,\delta)=(\eta_n,\delta_n)$, including when both routing conditions hold. The support-only JPEG route uses $(1/2,\delta_p)$, with $\delta_p$ estimated on clean physical-source samples. The flip route uses $(1/2,0)$. The final term adjusts the genuine-score baseline with strength $\gamma$ whenever $p_b(x)>\tau_b$. This calibration uses a higher threshold than view selection, so a support score in $(\tau_r,\tau_b]$ suffices to select JPEG without activating the calibration term. The supplementary material gives the fitting and calibration details.

\section{Experiments}

\subsection{Experimental Setup}
\paragraph{Unified robustness protocol.}
We evaluate whether a single detector can recognize digital manipulations and physical presentation attacks when both task identity and channel state are unknown at test time. All methods in Tables~\ref{tab:twoview} and~\ref{tab:backbones} train on FaceForensics++ (FF++, c23)~\cite{rossler2019ffpp} and CelebA-Spoof (CE)~\cite{zhang2020celeba} under three views (\texttt{clean}, \texttt{JPEG70}, and Gaussian noise $\sigma=10$). We evaluate DFD across five unseen benchmarks (CDFv2, DFDCP, DFDC~\cite{dolhansky2020dfdc}, WDF~\cite{zi2020wilddeepfake}, CDF++~\cite{wang2025fsvfm}) and FAS across six unseen benchmarks (MSU~\cite{wen2015msu}, CASIA~\cite{zhang2012casia}, Replay-Attack~\cite{chingovska2012replay}, OULU~\cite{boulkenafet2017oulu}, Axon, SiW-Mv2~\cite{liu2022siwmv2}) under \texttt{Clean} inputs and nine lossy conditions grouped into \texttt{JPEG} ($q\in\{70,30\}$), \texttt{Noise} ($\sigma\in\{10,20\}$), \texttt{Blur} ($r\in\{1.0,1.75\}$), \texttt{Resize} ($0.5\times$), and \texttt{Comb.}\ (\texttt{JPEG70+Blur}, \texttt{Gauss10+JPEG80}), with \texttt{L-Avg.}\ averaging all nine lossy conditions.
\begin{table*}[t]
\centering\small
\caption{\textbf{Robustness comparison under lossy channels.} All methods train on the identical joint source corpus (\texttt{FF++} $+$ \texttt{CelebA-Spoof}) with three views (\texttt{clean}, \texttt{JPEG70}, \texttt{Gauss10}) and report macro AUC (\%) across 5 unseen DFD benchmarks and 6 unseen FAS benchmarks. \texttt{L-Avg.}\ averages all nine lossy conditions. \texttt{Views} denotes test-time encoder passes. \best{Bold red} and \second{underlining} mark the top two values per column.}
\label{tab:twoview}
\vspace{-4pt}
\renewcommand{\arraystretch}{0.88}
\setlength{\tabcolsep}{2.8pt}
\resizebox{\textwidth}{!}{%
\begin{tabular}{llcrrrrrrr|rrrrrrr}
\toprule
& & & \multicolumn{7}{c|}{\textbf{Deepfake Detection (DFD, 5 Unseen Benchmarks)}} & \multicolumn{7}{c}{\textbf{Face Anti-Spoofing (FAS, 6 Unseen Benchmarks)}} \\
Method & Backbone & Views & Clean & JPEG & Noise & Blur & Resize & Comb. & \textbf{L-Avg.} & Clean & JPEG & Noise & Blur & Resize & Comb. & \textbf{L-Avg.} \\
\midrule
\multicolumn{17}{l}{\textit{Single-view baselines under unified three-view joint training}} \\
SICA (ICML\textquotesingle 26)~\cite{du2026sica} & CLIP ViT-L/14 & $1\times$ & 77.59 & 77.80 & 75.90 & 71.88 & 79.58 & 77.49 & 76.19 & 86.14 & 87.42 & 87.60 & 85.23 & 84.15 & 87.12 & 86.54 \\
FSFM (CVPR\textquotesingle 25)~\cite{wang2025fsfm} & FSFM ViT-B/16 & $1\times$ & 81.39 & 78.18 & 73.64 & 76.93 & 79.66 & 77.68 & 76.95 & 84.95 & 84.03 & 79.60 & 85.03 & 85.38 & 86.12 & 83.88 \\
FS-VFM~\cite{wang2025fsvfm} & FS-VFM ViT-B/16 & $1\times$ & \second{84.13} & \best{79.99} & 75.66 & 78.95 & 82.17 & \second{80.18} & 79.08 & 87.38 & 86.89 & 82.27 & 84.65 & 86.79 & 88.04 & 85.61 \\
\midrule
\multicolumn{17}{l}{\textit{\textbf{VLFFD} (CVPR\textquotesingle 25)~\cite{vlffd2025}: native setting, $+$ fixed JPEG TTA, and $+$ \textbf{NOVA}}} \\
VLFFD (3-view joint) & CLIP ViT-L/14 & $1\times$ & 79.32 & 78.16 & \second{77.34} & 73.58 & 79.08 & 77.50 & 76.91 & 91.40 & 92.02 & 88.63 & 92.58 & 91.78 & 90.24 & 90.97 \\
VLFFD $+$ TTA & CLIP ViT-L/14 & $2\times$ & 80.44 & 78.00 & \best{77.65} & 73.72 & 79.76 & 77.48 & 77.05 & \best{93.40} & \second{92.20} & 88.58 & \second{92.78} & \second{92.01} & 90.43 & 91.11 \\
\textbf{VLFFD $+$ NOVA} & CLIP ViT-L/14 & $2\times$ & 79.16 & 77.99 & 76.65 & 72.82 & 78.95 & 77.15 & 76.46 & \second{93.38} & \best{92.25} & \second{88.79} & \best{92.98} & \best{92.66} & 90.08 & \second{91.21} \\
\midrule
\multicolumn{17}{l}{\textit{\textbf{Effort} (ICML\textquotesingle 25)~\cite{yan2025effort}: native setting, $+$ fixed JPEG TTA, and $+$ \textbf{NOVA}}} \\
Effort (3-view joint) & CLIP ViT-L/14 & $1\times$ & 81.44 & 78.75 & 76.95 & 80.08 & 82.36 & 78.78 & 79.05 & 90.57 & 88.31 & 83.53 & 89.69 & 87.87 & 90.51 & 87.99 \\
Effort $+$ TTA & CLIP ViT-L/14 & $2\times$ & 82.55 & 78.52 & 76.12 & \second{80.78} & \second{83.09} & 78.68 & 79.03 & 90.91 & 88.74 & 84.93 & 90.44 & 89.88 & 90.53 & 88.80 \\
\textbf{Effort $+$ NOVA} & CLIP ViT-L/14 & $2\times$ & 82.97 & 78.30 & 76.17 & \best{81.09} & \best{83.57} & 78.75 & \second{79.13} & 91.82 & 90.00 & 86.05 & 91.17 & 90.10 & \second{91.58} & 89.75 \\
\midrule
\multicolumn{17}{l}{\textit{Proposed \textbf{NOVA} on self-supervised vision foundation backbones}} \\
\textbf{NOVA} & FS-VFM ViT-B/16 & $2\times$ & \best{84.33} & \second{79.83} & 77.27 & 79.05 & 82.37 & \best{80.31} & \best{79.48} & 88.47 & 87.99 & 87.49 & 85.35 & 87.47 & 88.81 & 87.42 \\
\textbf{NOVA} & DINOv3 ViT-L/16 & $2\times$ & 81.93 & 79.37 & 75.38 & 77.61 & 80.79 & 78.15 & 77.98 & 92.62 & 91.85 & \best{93.01} & 89.24 & 91.71 & \best{93.71} & \best{91.93} \\
\bottomrule
\end{tabular}}
\vspace{-9pt}
\end{table*}

\begin{table*}[t]
\centering\small
\caption{\textbf{Clean cross-dataset generalization and controlled joint-training analysis.} DFD reports frame-level AUC (\%) on five unseen datasets; FAS reports held-out video-level AUC (\%) under the MCIO leave-one-out protocol. Blocks~1--2 cite prior literature results~\cite{wang2025fsvfm,wang2025fsfm}. Block~3 compares local baselines ($1\times$) with \textbf{NOVA} ($2\times$) under single-task training and controlled equal-exposure four-fold joint training (per-fold breakdowns in Supplementary Material).}
\label{tab:clean}
\vspace{-4pt}
\renewcommand{\arraystretch}{0.88}
\setlength{\tabcolsep}{2.8pt}
\resizebox{\textwidth}{!}{%
\begin{tabular}{llrrrrrr|lrrrrr}
\toprule
\multicolumn{8}{c|}{\textbf{Deepfake Detection (DFD, Frame-Level AUC \% on Unseen Datasets)}} & \multicolumn{6}{c}{\textbf{Face Anti-Spoofing (FAS, Video-Level AUC \% on MCIO LOO)}} \\
DFD Method & Backbone & CDFv2 & DFDCP & DFDC & WDF & CDF++ & \textbf{Avg.} & FAS Method & OMI$\to$C & OCI$\to$M & OCM$\to$I & ICM$\to$O & \textbf{Avg.} \\
\midrule
\multicolumn{14}{l}{\textit{Block 1: Prior General Vision Backbones and Task-Specific SOTA (cited from FS-VFM~\cite{wang2025fsvfm})}} \\
Supervised (IN)~\cite{wang2025fsvfm} & ViT-B/16 & 77.43 & 74.07 & 71.09 & 75.86 & 72.52 & 74.19 & Supervised (IN)~\cite{wang2025fsvfm} & 99.52 & 98.74 & 96.91 & 94.62 & 97.45 \\
CLIP~\cite{radford2021clip} & ViT-B/16 & 73.47 & 78.40 & 71.88 & 75.78 & 72.75 & 74.46 & CLIP~\cite{radford2021clip} & 99.43 & 98.66 & 94.02 & 97.42 & 97.38 \\
MAE~\cite{wang2025fsvfm} & ViT-B/16 & 72.64 & 79.81 & 72.18 & 73.94 & 71.61 & 74.04 & MAE~\cite{wang2025fsvfm} & 89.96 & 94.87 & 91.13 & 90.29 & 91.56 \\
DINO~\cite{wang2025fsvfm} & ViT-B/16 & 73.88 & 77.31 & 72.78 & 75.08 & 68.51 & 73.51 & DINO~\cite{wang2025fsvfm} & 93.90 & 97.15 & 93.56 & 90.99 & 93.90 \\
FaRL~\cite{zheng2022farl} & ViT-B/16 & 73.13 & 76.56 & 73.90 & 76.61 & 71.04 & 74.25 & FaRL~\cite{zheng2022farl} & 99.40 & 98.15 & 96.98 & 90.27 & 96.20 \\
ProDet (NeurIPS\textquotesingle 24) & EffNet-B4 & 84.48 & 81.16 & 72.40 & 77.18 & 69.20 & 76.88 & SA-FAS (CVPR\textquotesingle 23)~\cite{sun2023sa_fas} & 95.37 & 96.55 & 97.54 & 96.23 & 96.42 \\
UDD (AAAI\textquotesingle 25) & CLIP-ViT & \best{86.90} & 85.60 & 75.80 & --- & --- & --- & TTDG-V (CVPR\textquotesingle 24)~\cite{ttdgv2024} & 98.18 & 98.48 & 98.18 & 96.15 & 97.75 \\
VLFFD (CVPR\textquotesingle 25)~\cite{vlffd2025} & CLIP-ViT & 83.15 & 83.21 & --- & 85.10 & --- & --- & ViTAF-ViT (ECCV\textquotesingle 22) & 98.91 & \best{99.68} & 97.15 & 98.42 & 98.54 \\
\midrule
\multicolumn{14}{l}{\textit{Block 2: Face Security Foundation Models (Original Paper Full Fine-Tuning Results)}} \\
FSFM (CVPR\textquotesingle 25)~\cite{wang2025fsfm} & ViT-B/16 & 85.05 & 85.50 & 80.20 & 85.26 & 81.29 & 83.46 & FSFM (CVPR\textquotesingle 25)~\cite{wang2025fsfm} & 99.41 & \second{99.15} & 99.03 & 97.11 & 98.68 \\
FS-VFM (Full FT)~\cite{wang2025fsvfm} & ViT-B/16 & \second{86.13} & \best{88.87} & \best{81.84} & 85.34 & \best{84.27} & \best{85.29} & FS-VFM (Full FT)~\cite{wang2025fsvfm} & \best{99.67} & 98.92 & 99.55 & \second{98.62} & \best{99.19} \\
\midrule
\multicolumn{14}{l}{\textit{Block 3: Local Single-Task Adaptation and Controlled Equal-Exposure Joint DF+FAS Comparison}} \\
Single-Task Base ($1\times$) & ViT-B/16 & 85.56 & \second{88.48} & 80.91 & \best{85.55} & \second{83.76} & \second{84.85} & Single-Task Base ($1\times$) & \second{99.53} & 98.46 & \best{99.69} & 98.49 & 99.04 \\
\textbf{Single-Task $+$ NOVA ($2\times$)} & ViT-B/16 & 85.76 & 88.38 & \second{81.38} & \second{85.31} & 83.43 & \second{84.85} & \textbf{Single-Task $+$ NOVA ($2\times$)} & \second{99.53} & 98.52 & \second{99.59} & \best{98.65} & \second{99.08} \\
\midrule[0.3pt]
Controlled Expert ($1\times$) & ViT-B/16 & 82.40 & 86.31 & 80.16 & 81.57 & 82.13 & 82.51 & Controlled Expert ($1\times$) & 98.78 & 95.11 & 96.23 & 92.40 & 95.63 \\
Joint Base ($1\times$, 4-fold mean) & ViT-B/16 & 77.32 & 79.66 & 78.48 & 81.37 & 80.44 & 79.45 & Joint Base ($1\times$, held-out) & 98.66 & 94.98 & 93.09 & 90.97 & 94.43 \\
Joint $+$ JPEG TTA ($2\times$) & ViT-B/16 & 76.90 & 79.63 & 78.57 & 81.05 & 78.74 & 78.98 & Joint $+$ JPEG TTA ($2\times$) & 98.31 & 95.71 & 92.86 & 91.08 & 94.49 \\
\textbf{Joint $+$ NOVA ($2\times$)} & ViT-B/16 & 80.54 & 80.62 & 80.11 & 81.80 & 82.23 & 81.06 & \textbf{Joint $+$ NOVA ($2\times$)} & 99.52 & 95.87 & 94.97 & 95.18 & 96.38 \\
\bottomrule
\end{tabular}}
\vspace{-9pt}
\end{table*}

\vspace{-4pt}
\paragraph{Clean cross-dataset protocol.}
Following FS-VFM~\cite{wang2025fsvfm}, Table~\ref{tab:clean} evaluates DFD trained on FF++ (frame-level AUC) and FAS under the MCIO leave-one-out (LOO) protocol with CE as auxiliary source (video-level AUC), alongside controlled equal-exposure four-fold joint models (\texttt{FF++} paired with \texttt{OMI+CE}, \texttt{OCI+CE}, \texttt{OCM+CE}, and \texttt{ICM+CE}).

\vspace{-4pt}
\paragraph{Implementation details.}
On the frozen encoder, NOVA fits 16 principal components, residual weights $(\alpha_d, \alpha_p) = (0.5, 0.4)$, digital clipping $[-0.5, 2.0]$, noise threshold $\tau_n = 0.5$ ($\eta_n = 0.65$), and digital genuine quantiles $(\tau_r, \tau_b) = (Q_{0.95}, Q_{0.99})$ solely on source data. Both fixed JPEG TTA and NOVA execute two encoder passes per input.

\vspace{-3pt}
\subsection{Robustness under Lossy Channels}
The strongest single-view baseline depends on the task (Table~\ref{tab:twoview}). FS-VFM records the highest DFD lossy mean (79.08), whereas VLFFD leads on lossy FAS (90.97). On the same FS-VFM encoder, NOVA improves both means, by 0.40 and 1.81 AUC points, respectively. The largest FAS gain is under additive noise (82.27 to 87.49), and clean DFD also improves (84.13 to 84.33). Thus the gain under noise does not come at the cost of clean digital detection on this encoder.

To separate the benefit of NOVA from that of a second encoder pass, we compare it with fixed JPEG TTA at the same two-view budget. On Effort~\cite{yan2025effort}, NOVA improves the lossy means by 0.10 points on DFD and 0.95 on FAS. On VLFFD~\cite{vlffd2025}, FAS gains 0.10 points while DFD loses 0.59. The extra view alone therefore cannot explain the gains on Effort, and fixed JPEG remains competitive on VLFFD.

Channel-level results clarify why the two task averages respond differently. On FS-VFM, noise is the only family for which NOVA gains more than one point on both tasks: DFD improves from 75.66 to 77.27 and FAS from 82.27 to 87.49. Under JPEG, FAS still improves by 1.10 points, while DFD falls by 0.16. Since each lossy condition receives equal weight within a task, the positive DFD mean can coexist with a small loss on recompressed inputs.

\vspace{-3pt}
\subsection{Clean Generalization and Joint Training Analysis}
Table~\ref{tab:clean} (Block~3) examines single-task compatibility and multi-task interference under clean inputs. Under single-task training, \textbf{NOVA} preserves strong cross-dataset DFD and cross-domain FAS generalization comparable to full fine-tuning of foundation models while surpassing \textbf{FSFM}~\cite{wang2025fsfm} on both tracks.

The controlled rows distinguish changes in training from changes in inference. At equal exposure, switching from task-specific experts to joint training lowers mean DFD from 82.51 to 79.45 and FAS from 95.63 to 94.43. Applying NOVA to those same joint checkpoints brings DFD to 81.06 and FAS to 96.38. Fixed JPEG TTA on the same checkpoints reaches 78.98 and 94.49. Thus NOVA recovers part of the digital deficit and exceeds the controlled physical expert, without further encoder training.

The extent of recovery also varies across held-out datasets. Relative to the joint base, NOVA improves AUC on all five digital targets and all four physical targets. On OULU, the joint model rises from 90.97 to 95.18 and exceeds the controlled expert (92.40). On Replay-Attack, it rises from 93.09 to 94.97 but remains below the expert (96.23). Thus, exceeding the expert on average for FAS does not imply full recovery on every held-out acquisition domain.

\begin{table}[t]
\centering\footnotesize
\caption{\textbf{Component ablations on a fixed joint FS-VFM encoder.} Both aggregation variants use heads anchored on shared genuine references. $\Delta$ gives the change in \texttt{L-Avg.}\ relative to $s_0$.}
\label{tab:ablation}
\vspace{-4pt}
\renewcommand{\arraystretch}{0.90}
\setlength{\tabcolsep}{2.2pt}
\resizebox{\columnwidth}{!}{%
\begin{tabular}{lcrrr|rrr}
\toprule
& & \multicolumn{3}{c|}{\textbf{DFD (5-DS)}} & \multicolumn{3}{c}{\textbf{FAS (6-DS)}} \\
Configuration & Views & Clean & L-Avg. & $\Delta$ & Clean & L-Avg. & $\Delta$ \\
\midrule
Base detector ($s_0$) & $1\times$ & 84.13 & 79.08 & --- & 87.38 & 85.61 & --- \\
\midrule
\multicolumn{8}{l}{\textit{A. Cross-task evidence aggregation}} \\
Both residuals $\relu$ & $1\times$ & 84.18 & 79.11 & $+0.03$ & 87.84 & 86.07 & $+0.46$ \\
Asym.\ clip $+$ phys.\ $\relu$ & $1\times$ & 84.30 & 79.26 & $+0.18$ & 87.43 & 85.71 & $+0.10$ \\
\midrule
\multicolumn{8}{l}{\textit{B. Second-view selection and calibration}} \\
Fixed $\mathrm{JPEG}_{80}$ TTA & $2\times$ & 83.64 & 79.25 & $+0.17$ & \second{88.39} & 86.77 & $+1.16$ \\
Fixed horizontal flip & $2\times$ & 84.24 & 79.25 & $+0.17$ & 87.49 & 85.84 & $+0.23$ \\
Unprojected PCA gate & $2\times$ & 84.03 & 79.21 & $+0.13$ & 87.96 & 86.53 & $+0.92$ \\
\midrule[0.3pt]
Orth.\ noise routing & $2\times$ & 84.24 & 79.45 & $+0.37$ & 87.45 & 86.70 & $+1.09$ \\
\quad $+$ Support \& shift corr. & $2\times$ & 84.20 & 79.36 & $+0.28$ & 87.96 & 86.86 & $+1.25$ \\
\quad $+$ Support calibration & $2\times$ & 84.17 & 79.31 & $+0.23$ & 88.24 & \second{87.26} & $+1.65$ \\
\midrule
\multicolumn{8}{l}{\textit{C. Aggregation and routing combined}} \\
NOVA w/o calibration & $2\times$ & \best{84.36} & \best{79.54} & $+0.46$ & 88.22 & 87.07 & $+1.46$ \\
\textbf{NOVA (Full)} & $2\times$ & \second{84.33} & \second{79.48} & $+0.40$ & \best{88.47} & \best{87.42} & $+1.81$ \\
\bottomrule
\end{tabular}}
\vspace{-8pt}
\end{table}

\begin{figure}[t]
    \centering
    \includegraphics[width=0.95\columnwidth]{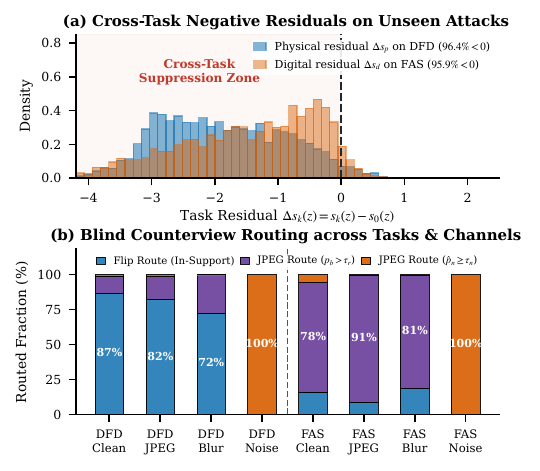}

    \caption{\textbf{Mechanistic verification on unseen benchmarks.} \textbf{(a)}~Task heads emit negative residuals on $>95\%$ of cross-task attacks, inducing suppression under signed fusion. \textbf{(b)}~Without task or channel priors, NOVA routes clean/mildly degraded DFD to \texttt{Flip}, non-noisy FAS to \texttt{JPEG} via $p_b > \tau_r$, and noisy inputs to \texttt{JPEG} via $\hat{p}_n \ge \tau_n$.}
    \label{fig:mechanism}

\end{figure}

\begin{table*}[t]
\centering\small
\caption{\textbf{Generalization across vision foundation backbones.} Within each group, the encoder and joint training data (\texttt{FF++} $+$ \texttt{CE}) are fixed across inference methods. Metrics and channel families follow Table~\ref{tab:twoview}.}
\label{tab:backbones}
\vspace{-4pt}
\renewcommand{\arraystretch}{0.86}
\setlength{\tabcolsep}{2.8pt}
\resizebox{\textwidth}{!}{%
\begin{tabular}{lcrrrrrrr|rrrrrrr}
\toprule
& & \multicolumn{7}{c|}{\textbf{Deepfake Detection (DFD, 5 Unseen Benchmarks)}} & \multicolumn{7}{c}{\textbf{Face Anti-Spoofing (FAS, 6 Unseen Benchmarks)}} \\
Backbone \& Method & Views & Clean & JPEG & Noise & Blur & Resize & Comb. & \textbf{L-Avg.} & Clean & JPEG & Noise & Blur & Resize & Comb. & \textbf{L-Avg.} \\
\midrule
\multicolumn{16}{l}{\textit{Base-scale vision foundation backbones (\texttt{ViT-B/16})}} \\
CLIP ViT-B/16 (Single)~\cite{radford2021clip} & $1\times$ & 73.63 & 74.35 & 70.82 & 67.47 & 74.11 & 73.19 & 71.75 & 87.87 & 87.24 & 86.09 & 70.75 & 85.64 & 86.27 & 82.93 \\
CLIP ViT-B/16 $+$ TTA & $2\times$ & 75.47 & 74.19 & 72.16 & 66.99 & 75.12 & 73.23 & 72.03 & 89.33 & 87.42 & 85.68 & 73.26 & 87.17 & 86.32 & 83.62 \\
\textbf{CLIP ViT-B/16 $+$ NOVA} & $2\times$ & 75.36 & 75.54 & 71.92 & 67.07 & 74.34 & 73.63 & 72.30 & 87.10 & 84.04 & 84.07 & 73.21 & 85.52 & 84.87 & 81.99 \\
\midrule[0.25pt]
SigLIP-2 ViT-B/16 (Single)~\cite{tschannen2025siglip2} & $1\times$ & 72.21 & 69.99 & 67.51 & 67.47 & 73.68 & 70.81 & 69.47 & 82.76 & 83.88 & 79.93 & 68.85 & 79.99 & 84.67 & 79.41 \\
SigLIP-2 ViT-B/16 $+$ TTA & $2\times$ & 73.16 & 69.88 & 68.73 & 67.59 & 74.44 & 70.81 & 69.83 & 85.03 & 84.37 & 80.99 & 73.45 & 83.16 & 85.52 & 81.31 \\
\textbf{SigLIP-2 ViT-B/16 $+$ NOVA} & $2\times$ & 73.06 & 70.41 & 68.69 & 66.55 & 74.00 & 71.09 & 69.72 & 83.15 & 82.64 & 80.45 & 70.09 & 80.29 & 83.68 & 79.33 \\
\midrule[0.25pt]
DINOv3 ViT-B/16 (Single)~\cite{simeoni2025dinov3} & $1\times$ & 74.84 & 72.42 & 74.41 & 71.19 & 76.00 & 74.76 & 73.50 & 87.37 & 87.84 & 85.97 & 78.78 & 84.94 & 86.74 & 84.84 \\
DINOv3 ViT-B/16 $+$ TTA & $2\times$ & 76.00 & 72.27 & 74.15 & 71.80 & 76.95 & 74.63 & 73.63 & 88.10 & 88.25 & 86.48 & 83.58 & 87.04 & 87.53 & 86.53 \\
\textbf{DINOv3 ViT-B/16 $+$ NOVA} & $2\times$ & 75.96 & 73.11 & 73.87 & 71.23 & 76.21 & 74.71 & 73.56 & 89.41 & 89.78 & 87.17 & 83.11 & 87.84 & 88.07 & 87.12 \\
\midrule[0.25pt]
FS-VFM ViT-B/16 (Single)~\cite{wang2025fsvfm} & $1\times$ & \second{84.13} & \best{79.99} & 75.66 & \second{78.95} & \second{82.17} & \second{80.18} & \second{79.08} & 87.38 & 86.89 & 82.27 & 84.65 & 86.79 & 88.04 & 85.61 \\
\textbf{FS-VFM ViT-B/16 $+$ NOVA} & $2\times$ & \best{84.33} & \second{79.83} & \best{77.27} & \best{79.05} & \best{82.37} & \best{80.31} & \best{79.48} & 88.47 & 87.99 & 87.49 & 85.35 & 87.47 & 88.81 & 87.42 \\
\midrule
\multicolumn{16}{l}{\textit{Large-scale vision foundation backbones (\texttt{ViT-L/14} and \texttt{ViT-L/16})}} \\
CLIP ViT-L/14 (Single)~\cite{radford2021clip} & $1\times$ & 79.77 & 79.35 & 75.01 & 72.01 & 77.71 & 77.10 & 76.07 & \second{91.25} & 88.35 & 86.33 & \second{85.34} & 87.62 & 90.25 & 87.57 \\
\textbf{CLIP ViT-L/14 $+$ NOVA} & $2\times$ & 80.09 & 79.53 & 75.27 & 71.78 & 78.26 & 76.92 & 76.14 & 90.10 & 86.99 & 86.78 & 85.74 & 87.41 & 89.54 & 87.28 \\
\midrule[0.25pt]
SigLIP-2 ViT-L/16 (Single)~\cite{tschannen2025siglip2} & $1\times$ & 73.83 & 72.58 & 69.52 & 67.33 & 73.88 & 71.64 & 70.67 & 86.00 & 85.98 & 82.03 & 79.72 & 83.87 & 86.36 & 83.56 \\
\textbf{SigLIP-2 ViT-L/16 $+$ NOVA} & $2\times$ & 74.55 & 73.08 & 69.66 & 66.73 & 73.81 & 71.52 & 70.64 & 86.30 & 85.84 & 82.90 & 81.51 & 85.31 & 86.54 & 84.32 \\
\midrule[0.25pt]
DINOv3 ViT-L/16 (Single)~\cite{simeoni2025dinov3} & $1\times$ & 81.59 & 79.39 & \second{75.84} & 78.00 & 81.02 & 78.48 & 78.27 & 90.51 & \second{90.98} & \second{90.67} & 84.55 & \second{90.40} & \second{92.64} & \second{89.79} \\
\textbf{DINOv3 ViT-L/16 $+$ NOVA} & $2\times$ & 81.93 & 79.37 & 75.38 & 77.61 & 80.79 & 78.15 & 77.98 & \best{92.62} & \best{91.85} & \best{93.01} & \best{89.24} & \best{91.71} & \best{93.71} & \best{91.93} \\
\bottomrule
\end{tabular}}
\vspace{-14pt}
\end{table*}

\vspace{-3pt}
\subsection{Component Ablations and Mechanistic Analysis}
\paragraph{Cross-task evidence aggregation.}
On held-out attacks, the complementary head produces a negative residual in over 95\% of cases (Figure~\ref{fig:mechanism}(a)). Such a residual lowers the signed score whenever that head has positive weight. With one encoder pass, retaining positive residuals from both heads improves lossy FAS by 0.46 points over the base detector (Table~\ref{tab:ablation}, Part~A). Allowing a bounded negative digital contribution raises lossy DFD from 79.11 to 79.26, while lossy FAS falls from 86.07 to 85.71.

\begin{figure}[b]
    \centering
    \includegraphics[width=\columnwidth]{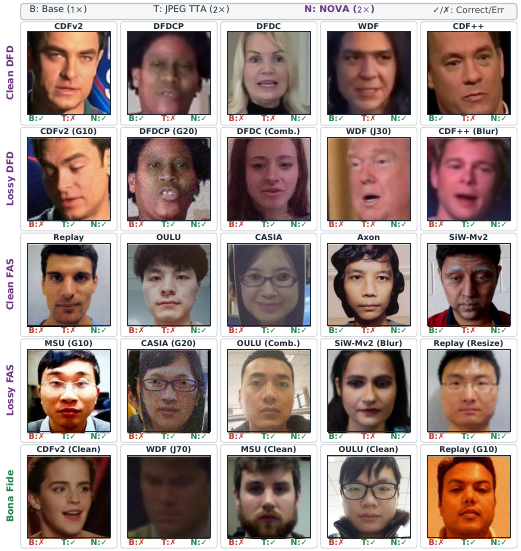}

    \caption{\textbf{Qualitative results on 25 unseen samples} across clean/lossy DFD, clean/lossy FAS, and bona fide faces. Static JPEG TTA (\texttt{T}) often misses clean deepfakes, while single-view (\texttt{B}) fails on noisy or physical inputs; \textbf{NOVA} (\texttt{N}) succeeds across regimes.}
    \label{fig:cases}

\end{figure}

\paragraph{Score-orthogonal view routing.}
Fixed JPEG improves lossy FAS by 1.16 points but lowers clean DFD by 0.49. Flipping preserves clean DFD with a smaller lossy FAS gain (0.23). The gate on unprojected features trails flipping on clean DFD and JPEG on lossy FAS (Table~\ref{tab:ablation}, Part~B). Figure~\ref{fig:mechanism}(b) shows how NOVA uses the alternatives: noisy inputs predominantly take the JPEG route, whereas clean and mildly degraded digital inputs more often take the flip route. With aggregation enabled, support calibration adds 0.35 points on lossy FAS at a cost of 0.06 on lossy DFD (Table~\ref{tab:ablation}, Part~C). Figure~\ref{fig:cases} illustrates individual decisions across these regimes.

The routing ablation further distinguishes view selection from score calibration. With the base detector held fixed, noise-only routing matches the clean DFD score of fixed flipping (84.24) while recovering much of the lossy FAS benefit of fixed JPEG (86.70 versus 86.77). Adding source support and shift correction brings lossy FAS to 86.86, and support calibration raises it to 87.26. The latter comparison keeps the view-selection rule fixed: the additional gain comes from changing the ranking of the fused scores after routing.

The gap between the two fixed views is also visible within a single task. In Figure~\ref{fig:mechanism}(b), the router selects the flip for 87\% of clean DFD inputs but selects JPEG for all DFD inputs in the noise condition. On clean FAS inputs, both branches are used. These frequencies describe how the policy responds to the test conditions. The matched-budget AUC comparisons above measure whether those choices improve the ranking of attacks and genuine faces.

\raggedbottom
\subsection{Generalization across Vision Backbones}\label{sec:backbones}
Table~\ref{tab:backbones} compares each encoder with its own single-view baseline. On DINOv3 ViT-L/16, NOVA raises the FAS lossy mean from 89.79 to 91.93. Blur accounts for the largest family-level gain (84.55 to 89.24), followed by noise (90.67 to 93.01). On the same encoder, clean DFD rises from 81.59 to 81.93, yet the DFD lossy mean falls from 78.27 to 77.98. The physical improvement therefore transfers across several channels, while the clean digital gain does not persist under degradation. On CLIP, the DFD lossy mean improves at both scales and the FAS mean declines at both. Among the encoders evaluated here, FS-VFM with NOVA gives the highest DFD lossy mean and DINOv3 ViT-L/16 with NOVA the highest FAS lossy mean.

The DINOv3 comparison at base scale provides a second test of the role of backbone size. On ViT-B/16, NOVA raises the FAS lossy mean from 84.84 to 87.12, a gain of 2.28 points, close to the 2.14-point gain on ViT-L/16. The larger encoder starts from a stronger FAS baseline, but the gain from changing the readout is similar at the two scales. On the base encoder, fixed JPEG TTA already reaches 86.53, leaving a smaller 0.59-point advantage for NOVA at matched inference cost.

At the same ViT-B/16 scale, fixed JPEG TTA leads NOVA on lossy FAS by 1.63 points on CLIP and 1.98 on SigLIP-2. The channels responsible differ. On CLIP the two methods are nearly tied under blur (73.26 and 73.21), but fixed JPEG leads by 3.38 points under recompression. On SigLIP-2, blur itself accounts for a 3.36-point gap. These paired comparisons identify different failure conditions even for encoders with the same patch size and inference budget.

\vspace{-6pt}
\section{Conclusion and Discussion}
\vspace{-3pt}

We studied unified physical--digital face security across lossy channels and identified two structural bottlenecks: cross-task evidence suppression, where negative residuals on inputs lacking task-specific cues cancel positive forgery evidence; and asymmetric probe sensitivity with prediction-biased gating under primary logit collinearity. Without test-time priors, \textbf{NOVA} integrates closed-form \textbf{Cross-Task Evidence Aggregation} and \textbf{Score-Orthogonal View Routing}, recovering joint training degradation and advancing lossy-channel robustness across 11 benchmarks, 10 channel conditions, and diverse vision backbones.

\vspace{-6pt}
\paragraph{Limitations and future work.}
While \textbf{NOVA} removes readout suppression and routing shortcuts on frozen encoders, gradient competition still arises under imbalanced joint sources, and fixed source thresholds remain sensitive to domain shifts. End-to-end orthogonal training and video calibration merit future work.

{
\section*{LLM Usage Statement}
We used OpenAI Codex to explore research ideas, develop and run experiment scripts, look up related work, check reported values against stored results, and draft manuscript text and \LaTeX{} tables. We used DeepSeek to discuss the interpretation of experimental results and Gemini~4 to edit the English prose. We also used OpenAI's image generation tool to illustrate the framework in Figure~\ref{fig:overview}. The authors take responsibility for the manuscript and its scientific claims.
{\small\bibliographystyle{ieeenat_fullname}
\bibliography{references}}
}
\clearpage
\definecolor{cvprblue}{rgb}{0.21,0.49,0.74}

\definecolor{resultred}{rgb}{0.75,0.05,0.05}
\providecommand{\best}[1]{\textcolor{resultred}{\textbf{#1}}}
\providecommand{\second}[1]{\underline{#1}}
\providecommand{\relu}{\operatorname{ReLU}}

\def\paperID{00000}
\def\confName{CVPR}
\def\confYear{2027}


\maketitlesupplementary
\setcounter{page}{1}
\appendix
\setcounter{table}{4}
\setcounter{figure}{4}
\setcounter{equation}{4}

\noindent
This supplementary material complements the main paper in four parts:
Section~\ref{sec:supp_fitting} provides the closed-form fitting and calibration equations referenced in Section~3.3;
Section~\ref{sec:supp_protocols} details the benchmark statistics and evaluation protocols referenced in Figure~1 and Section~4.1;
Section~\ref{sec:supp_folds} reports the per-fold joint-training results promised in Table~2;
and Section~\ref{sec:supp_visuals} presents dataset-level breakdowns and routing visualizations supporting Section~4.

\section{Fitting and Calibration Details}
\label{sec:supp_fitting}

All post-encoder parameters in \textbf{NOVA} are estimated in closed form on the joint source training set, which combines FaceForensics++~\cite{rossler2019ffpp} as the digital source and CelebA-Spoof~\cite{zhang2020celeba} as the physical source under three training views: clean images, JPEG compression at quality 70, and Gaussian noise with standard deviation 10. No unseen test benchmarks are accessed during fitting. Below, $\mu(\cdot)$ and $\sigma(\cdot)$ denote the sample mean and standard deviation on source data, where the subscript $k \in \{d, p\}$ indexes the digital or physical source and $(k, 0)$ denotes its genuine subset.

\paragraph{Task-head fitting and score alignment.}
Given frozen encoder features $z = f_\theta(x)$, we fit a linear ridge classifier $\ell_k(z)$ with regularization weight $2000$ for each task $k \in \{d, p\}$. To prevent acquisition differences between datasets from causing false positives on genuine faces~\cite{jia2020ssdg,wang2025fsvfm}, ridge regression assigns equal total sample weight to three groups: attacks from source $k$, genuine faces from source $k$, and genuine faces from the other source. We then align each raw head output to the base logit $s_0(z)$ through $s_k(z) = a_k \ell_k(z) + b_k$, with
\begin{equation}
a_k = \frac{\sigma_k(s_0)}{\sigma_k(\ell_k)}, \qquad
b_k = \mu_{d,0}(s_0) - a_k\,\mu_{k,0}(\ell_k).
\label{eq:supp_affine}
\end{equation}
Here, $a_k$ matches the score spread of head $k$ to the base logit on source $k$, and $b_k$ anchors genuine faces from both sources to a shared baseline. As defined in Eq.~(2) of the main paper, the single-view score $R(x)$ adds the aligned residuals $s_k(z) - s_0(z)$ to $s_0(z)$ after clipping the digital residual and taking the positive part of the physical residual.

\paragraph{Orthogonal observers and probe calibration.}
To route inputs without leaking the primary attack prediction, we extract the standardized top-16 principal components $\tilde{z}$ of $z$ on the source set and construct two orthonormal SVD bases:
\begin{itemize}
    \item \textbf{Noise basis:} a two-column basis obtained via SVD of the linear ridge map from $\tilde{z}$ to the base logit and its offline JPEG recompression shift.
    \item \textbf{Support basis:} a three-column basis obtained via SVD of the within-task attack--genuine mean feature differences for both tasks and the covariance vector between $\tilde{z}$ and $s_0$ on the digital source.
\end{itemize}
Projecting $\tilde{z}$ onto the orthogonal complement of each basis in Eq.~(3) removes linear correlation with the base logit. On the noise-orthogonal subspace, we append log-variance statistics of grayscale intensity, spatial gradients, and Laplacian responses from a $128\times 128$ thumbnail along with quadratic terms, and fit a ridge regressor with regularization weight $50$ to distinguish noisy source views from clean and compressed views. This yields the noise score $\hat{p}_n(x) \in [0, 1]$. On the support-orthogonal subspace, a linear ridge regressor with regularization weight $100$ separates physical-source from digital-source genuine faces to produce the support score $p_b(x)$.

Inputs exceeding the noise threshold $\tau_n$ or the routing quantile $\tau_r$ are sent to the $\mathrm{JPEG}_{80}$ probe; all remaining inputs use horizontal flipping. Because JPEG recompression systematically shifts classifier logits, we estimate the expected shift $\delta$ and the support calibration slope $\gamma$ in Eq.~(4) directly on source data:
\begin{equation}
\delta = \mu\bigl(s_0(\mathrm{JPEG}_{80}(x)) - s_0(x)\bigr), \quad
\gamma = \frac{\mu_{d,0}(s_0) - \mu_{p,0}(s_0)}{\mu_{p,0}\bigl(\max(0,\, p_b - \tau_r)\bigr)}.
\label{eq:supp_calib}
\end{equation}
Specifically, the physical-route offset $\delta_p$ averages the JPEG logit shift over clean physical-source samples, whereas the noise-route offset $\delta_n$ averages the shift equally across noisy digital and physical source samples. The routing threshold $\tau_r$ and calibration threshold $\tau_b$ are fixed to the 95th and 99th percentiles of $p_b$ on digital-source genuine faces.

\section{Experimental Protocols}
\label{sec:supp_protocols}

\begin{table*}[t]
\centering\footnotesize
\caption{\textbf{Summary of unseen evaluation benchmarks and test channel conditions.} Left: genuine and attack test sample counts for the five DFD and six FAS benchmarks in the unified evaluation protocol. Right: image-domain operations defining the ten test conditions, where \texttt{clean}, \texttt{JPEG70}, and \texttt{Gauss10} are used on source data during training and the remaining seven lossy conditions are unseen.}
\label{tab:supp_benchmarks}
\setlength{\tabcolsep}{5.0pt}
\resizebox{\textwidth}{!}{%
\begin{tabular}[t]{llrr}
\toprule
\textbf{Benchmark} & \textbf{Task} & \textbf{Genuine} & \textbf{Attack} \\
\midrule
CDFv2 & DFD & 3,425 & 10,843 \\
DFDCP & DFD & 6,145 & 11,677 \\
DFDC~\cite{dolhansky2020dfdc} & DFD & 9,598 & 9,734 \\
WDF~\cite{zi2020wilddeepfake} & DFD & 1,584 & 1,640 \\
CDF++~\cite{wang2025fsvfm} & DFD & 432 & 5,038 \\
\midrule
MSU~\cite{wen2015msu} & FAS & 120 & 400 \\
CASIA~\cite{zhang2012casia} & FAS & 166 & 532 \\
Replay-Attack~\cite{chingovska2012replay} & FAS & 160 & 800 \\
OULU~\cite{boulkenafet2017oulu} & FAS & 720 & 2,880 \\
Axon & FAS & 29 & 240 \\
SiW-Mv2~\cite{liu2022siwmv2} & FAS & 522 & 724 \\
\bottomrule
\end{tabular}\hspace{18pt}%
\begin{tabular}[t]{lll}
\toprule
\textbf{Family} & \textbf{Condition} & \textbf{Image-Domain Operation} \\
\midrule
\texttt{Clean} & \texttt{clean} & Unmodified RGB test image \\
\texttt{JPEG} & \texttt{JPEG70} & JPEG recompression at quality 70 (4:2:0) \\
\texttt{JPEG} & \texttt{JPEG30} & JPEG recompression at quality 30 (4:2:0) \\
\texttt{Noise} & \texttt{Gauss10} & Additive Gaussian noise ($\sigma = 10/255$) \\
\texttt{Noise} & \texttt{Gauss20} & Additive Gaussian noise ($\sigma = 20/255$) \\
\texttt{Blur} & \texttt{Blur1.0} & Gaussian blur with radius $1.0$ px \\
\texttt{Blur} & \texttt{Blur1.75} & Gaussian blur with radius $1.75$ px \\
\texttt{Resize} & \texttt{Resize0.5x} & Bilinear $0.5\times$ downsample then $2\times$ upsample \\
\texttt{Comb.} & \texttt{JPEG70+Blur} & \texttt{JPEG70} followed by \texttt{Blur1.0} \\
\texttt{Comb.} & \texttt{Gauss10+JPEG80} & \texttt{Gauss10} followed by JPEG quality 80 \\
\midrule
\texttt{Macro} & \texttt{L-Avg.} & Unweighted mean across all 9 lossy conditions \\
\bottomrule
\end{tabular}}
\end{table*}

\paragraph{Unified evaluation protocol.}
Table~\ref{tab:supp_benchmarks} lists the 11 unseen test benchmarks and 10 channel conditions used throughout our unified robustness experiments. All inputs are aligned face crops resized to $224\times 224$. Every channel degradation is applied directly in 8-bit RGB pixel space prior to input resizing and normalization, using fixed per-sample random seeds for additive noise so all methods observe identical degraded images. Following standard practice~\cite{wang2025fsvfm}, we report frame-level ROC AUC on the five DFD benchmarks across all experiments, image-level ROC AUC across the six FAS benchmarks in the unified channel protocol, and video-level ROC AUC on the held-out target domain under the four-fold MCIO leave-one-out protocol in Table~2.

\paragraph{Motivation study setup.}
Figure~1 of the main paper uses three diagnostic setups to illustrate the challenges of unified detection. Panel~(a) evaluates the official pre-trained FS-VFM~\cite{wang2025fsvfm} deepfake expert and leave-one-out anti-spoofing experts directly on clean cross-task benchmarks without adaptation. Panel~(b) applies progressive blur, JPEG compression, and Gaussian sensor noise to test images and tracks ROC AUC for the official FAS expert across the six physical benchmarks and for the official DFD expert on WildDeepfake as well as the six-dataset digital suite of~\cite{wang2025fsvfm}, which additionally includes DeepFakeFace~\cite{song2023dff}. Panel~(c) evaluates a single unified FS-VFM detector across the 11 unseen benchmarks in Table~\ref{tab:supp_benchmarks}, reporting macro AUC gains over single-view inference when pairing the original image with fixed JPEG recompression, fixed horizontal flipping, or \textbf{NOVA}.

\section{Per-Fold Joint Training Breakdown}
\label{sec:supp_folds}

\begin{figure*}[t]
    \centering
    \includegraphics[width=\textwidth]{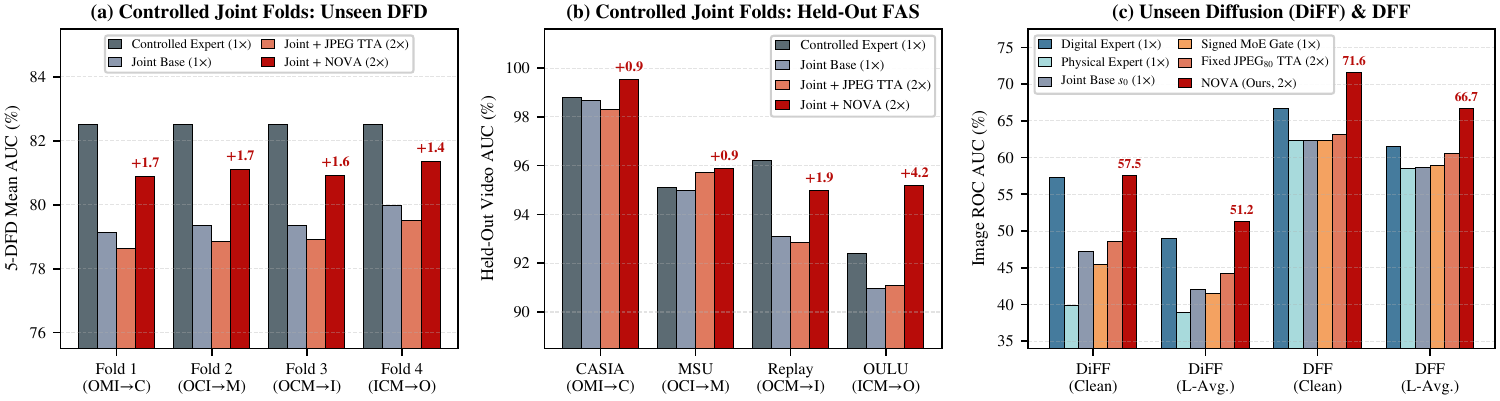}
    \vspace{-14pt}
    \caption{\textbf{Per-fold clean joint-training recovery and unseen diffusion forgery detection.} \textbf{(a, b)} Across all four controlled equal-exposure joint training folds, naive joint fine-tuning degrades both DFD and held-out FAS relative to matched single-task experts, whereas \textbf{NOVA} consistently improves every fold on both tasks. \textbf{(c)} On unseen diffusion~\cite{cheng2024diff} and generative~\cite{song2023dff} facial forgeries, signed MoE gating~\cite{xie2025suede} falls below the joint base detector due to negative physical residuals, while \textbf{NOVA} prevents cross-task cancellation.}
    \label{fig:supp_folds_diff}
    \vspace{-4pt}
\end{figure*}

\begin{table*}[t]
\centering\footnotesize
\caption{\textbf{Per-fold clean evaluation of controlled equal-exposure joint training}, expanding Block~3 of Table~2 in the main paper. Every fold starts from the same pre-trained FS-VFM ViT-B/16 checkpoint and trains for $8{,}000$ steps with equal digital and physical exposure ($4{,}000$ updates on FaceForensics++ and $4{,}000$ updates on three MCIO domains plus CelebA-Spoof). We report frame-level AUC (\%) on the five unseen DFD benchmarks and video-level AUC (\%) on the held-out FAS target domain.}
\label{tab:supp_folds}
\setlength{\tabcolsep}{5.2pt}
\resizebox{\textwidth}{!}{%
\begin{tabular}{llrrrrrr|lr}
\toprule
\textbf{Joint Training Fold} & \textbf{Method} & \textbf{CDFv2} & \textbf{DFDCP} & \textbf{DFDC} & \textbf{WDF} & \textbf{CDF++} & \textbf{DFD Avg.} & \textbf{Held-Out FAS Target} & \textbf{FAS AUC} \\
\midrule
Fold 1 (\texttt{FF++ \& OMI+CE}) & Joint Base ($1\times$) & 77.84 & 78.37 & 78.38 & 80.81 & 80.26 & 79.13 & CASIA & 98.66 \\
 & Joint + JPEG TTA ($2\times$) & 77.40 & 78.32 & 78.50 & 80.38 & 78.61 & 78.64 & CASIA & 98.31 \\
 & \textbf{Joint + NOVA ($2\times$)} & \textbf{81.09} & \textbf{79.41} & \textbf{80.04} & \textbf{81.63} & \textbf{82.23} & \textbf{80.88} & CASIA & \textbf{99.52} \\
\midrule[0.25pt]
Fold 2 (\texttt{FF++ \& OCI+CE}) & Joint Base ($1\times$) & 77.21 & 79.36 & 78.40 & 81.45 & 80.35 & 79.35 & MSU & 94.98 \\
 & Joint + JPEG TTA ($2\times$) & 76.67 & 79.32 & 78.52 & 81.19 & 78.61 & 78.86 & MSU & 95.71 \\
 & \textbf{Joint + NOVA ($2\times$)} & \textbf{80.91} & \textbf{80.60} & \textbf{79.81} & \textbf{81.67} & \textbf{82.51} & \textbf{81.10} & MSU & \textbf{95.87} \\
\midrule[0.25pt]
Fold 3 (\texttt{FF++ \& OCM+CE}) & Joint Base ($1\times$) & 76.30 & 79.81 & 78.10 & 81.69 & 80.86 & 79.35 & Replay-Attack & 93.09 \\
 & Joint + JPEG TTA ($2\times$) & 76.04 & 79.79 & 78.10 & 81.47 & 79.12 & 78.90 & Replay-Attack & 92.86 \\
 & \textbf{Joint + NOVA ($2\times$)} & \textbf{79.59} & \textbf{80.05} & \textbf{80.07} & \textbf{82.58} & \textbf{82.27} & \textbf{80.91} & Replay-Attack & \textbf{94.97} \\
\midrule[0.25pt]
Fold 4 (\texttt{FF++ \& ICM+CE}) & Joint Base ($1\times$) & 77.94 & 81.11 & 79.05 & 81.53 & 80.28 & 79.98 & OULU & 90.97 \\
 & Joint + JPEG TTA ($2\times$) & 77.51 & 81.10 & 79.16 & 81.16 & 78.62 & 79.51 & OULU & 91.08 \\
 & \textbf{Joint + NOVA ($2\times$)} & \textbf{80.57} & \textbf{82.42} & \textbf{80.54} & \textbf{81.35} & \textbf{81.91} & \textbf{81.36} & OULU & \textbf{95.18} \\
\midrule
\textbf{Four-Fold Mean} & Joint Base ($1\times$) & 77.32 & 79.66 & 78.48 & 81.37 & 80.44 & 79.45 & Held-Out Mean & 94.43 \\
 & Joint + JPEG TTA ($2\times$) & 76.90 & 79.63 & 78.57 & 81.05 & 78.74 & 78.98 & Held-Out Mean & 94.49 \\
 & \textbf{Joint + NOVA ($2\times$)} & \textbf{80.54} & \textbf{80.62} & \textbf{80.11} & \textbf{81.80} & \textbf{82.23} & \textbf{81.06} & Held-Out Mean & \textbf{96.38} \\
\bottomrule
\end{tabular}}
\end{table*}

Table~\ref{tab:supp_folds} and Figure~\ref{fig:supp_folds_diff}(a, b) present the individual fold results behind the four-fold averages reported in Block~3 of Table~2 in the main paper. Across every fold, applying static JPEG test-time augmentation hurts clean deepfake detection because recompression smooths out subtle synthesis artifacts. In contrast, \textbf{NOVA} improves both unseen deepfake detection and held-out face anti-spoofing on all four folds using the exact same frozen joint checkpoints. Figure~\ref{fig:supp_folds_diff}(c) further confirms on unseen diffusion and generative facial forgeries~\cite{cheng2024diff,song2023dff} that non-negative residual aggregation prevents the physical branch from suppressing unfamiliar digital synthesis cues.

\section{Additional Dataset-Level and Routing Results}
\label{sec:supp_visuals}

\begin{table*}[t]
\centering\footnotesize
\caption{\textbf{Per-dataset robustness breakdown (\texttt{Clean / L-Avg.} ROC AUC \%) across the 11 unseen benchmarks}, complementing Table~1 of the main paper. All detectors are trained on the same three-view joint source dataset, and \texttt{L-Avg.} denotes the mean over all nine lossy channel conditions. \best{Bold red} and \second{underlining} mark the best and second-best results separately for \texttt{Clean} and \texttt{L-Avg.} in each row.}
\label{tab:supp_per_dataset}
\setlength{\tabcolsep}{4.0pt}
\resizebox{\textwidth}{!}{%
\begin{tabular}{llcccccccc}
\toprule
\textbf{Benchmark} & \textbf{Task} & \textbf{SICA}~\cite{du2026sica} & \textbf{FSFM}~\cite{wang2025fsfm} & \textbf{VLFFD}~\cite{vlffd2025} & \textbf{Effort}~\cite{yan2025effort} & \textbf{Effort + NOVA} & \textbf{FS-VFM}~\cite{wang2025fsvfm} & \textbf{NOVA (FS-VFM)} & \textbf{NOVA (DINOv3-L)} \\
\midrule
CDFv2 & DFD & 86.19 / 80.00 & 83.90 / 79.57 & 86.17 / 78.22 & \second{90.30} / \second{82.61} & \best{91.86} / \best{82.62} & 86.16 / 81.31 & 86.41 / 81.77 & 87.89 / 80.40 \\
DFDCP & DFD & 81.21 / 77.40 & 82.16 / 77.69 & 81.88 / 75.75 & 81.69 / 80.47 & 81.81 / 80.19 & \second{86.52} / 81.10 & \best{86.65} / \second{81.23} & 85.76 / \best{81.50} \\
DFDC & DFD & 77.41 / 74.81 & 79.39 / 76.63 & 78.15 / 75.67 & 80.38 / 78.21 & \best{81.48} / \second{78.47} & 81.21 / 78.26 & \second{81.35} / \best{78.76} & 76.16 / 75.13 \\
WDF & DFD & 81.51 / 81.87 & 80.90 / 76.49 & 85.32 / \best{84.49} & \second{85.74} / \second{83.44} & \best{87.11} / 83.34 & 84.89 / 79.33 & 85.57 / 80.16 & 84.96 / 81.12 \\
CDF++ & DFD & 61.62 / 66.87 & 80.61 / 74.36 & 65.06 / 70.45 & 69.07 / 70.54 & 72.60 / 71.05 & \best{81.87} / \second{75.40} & \second{81.70} / \best{75.47} & 74.89 / 71.75 \\
\midrule[0.3pt]
\textbf{5-DFD Mean} & \textbf{Macro} & 77.59 / 76.19 & 81.39 / 76.95 & 79.32 / 76.91 & 81.44 / 79.05 & 82.97 / \second{79.13} & \second{84.13} / 79.08 & \best{84.33} / \best{79.48} & 81.93 / 77.98 \\
\midrule
MSU & FAS & 69.49 / 76.38 & 74.88 / 77.01 & 84.23 / 84.82 & 80.66 / 81.13 & 83.46 / 83.03 & 84.21 / 84.05 & \second{84.59} / \second{86.53} & \best{86.59} / \best{91.26} \\
CASIA & FAS & 99.15 / 98.76 & 87.85 / 87.83 & \second{99.53} / \second{99.55} & 99.28 / 98.90 & 99.24 / 99.34 & 91.48 / 89.84 & 91.29 / 89.80 & \best{99.82} / \best{99.74} \\
Replay-Attack & FAS & 88.52 / 81.40 & 91.35 / 87.61 & \second{95.31} / 89.36 & 91.37 / 89.19 & 94.78 / 91.51 & 90.33 / 89.00 & 91.98 / \second{92.09} & \best{95.45} / \best{94.01} \\
OULU & FAS & 76.72 / 87.81 & 88.52 / 85.53 & 75.10 / \second{88.10} & 81.33 / 77.43 & 83.02 / 82.70 & \second{89.40} / 87.71 & 88.57 / 87.63 & \best{89.49} / \best{90.88} \\
Axon & FAS & 98.74 / 94.21 & 91.61 / 90.06 & \best{99.04} / 94.85 & \second{99.02} / 95.78 & \second{99.02} / \best{96.65} & 92.37 / 87.11 & 94.38 / 89.28 & 96.74 / 93.35 \\
SiW-Mv2 & FAS & 84.21 / 80.69 & 75.50 / 75.28 & \best{95.20} / \best{89.15} & \second{91.75} / \second{85.52} & 91.40 / 85.25 & 76.47 / 75.95 & 80.00 / 79.17 & 87.65 / 82.30 \\
\midrule[0.3pt]
\textbf{6-FAS Mean} & \textbf{Macro} & 86.14 / 86.54 & 84.95 / 83.88 & 91.40 / \second{90.97} & 90.57 / 87.99 & \second{91.82} / 89.75 & 87.38 / 85.61 & 88.47 / 87.42 & \best{92.62} / \best{91.93} \\
\bottomrule
\end{tabular}}
\end{table*}

\begin{figure*}[t]
    \centering
    \includegraphics[width=\textwidth]{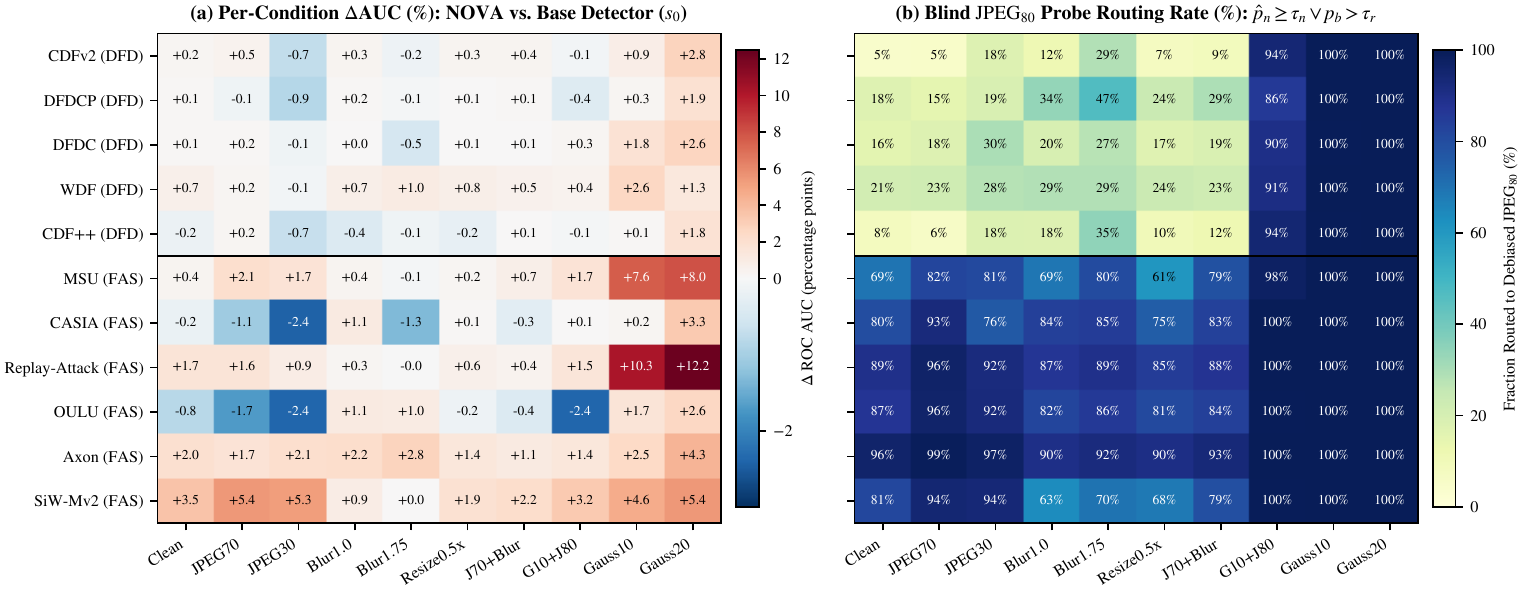}
    \vspace{-14pt}
    \caption{\textbf{Per-condition performance gain and blind view routing across all 110 unseen benchmark--channel cells} on the joint FS-VFM ViT-B/16 detector. \textbf{(a)} ROC AUC improvement of \textbf{NOVA} over single-view inference. \textbf{(b)} Percentage of test inputs blindly routed to the debiased $\mathrm{JPEG}_{80}$ view, with the remainder routed to horizontal flipping.}
    \label{fig:supp_heatmap}
    \vspace{-4pt}
\end{figure*}

\begin{figure*}[t]
    \centering
    \includegraphics[width=\textwidth]{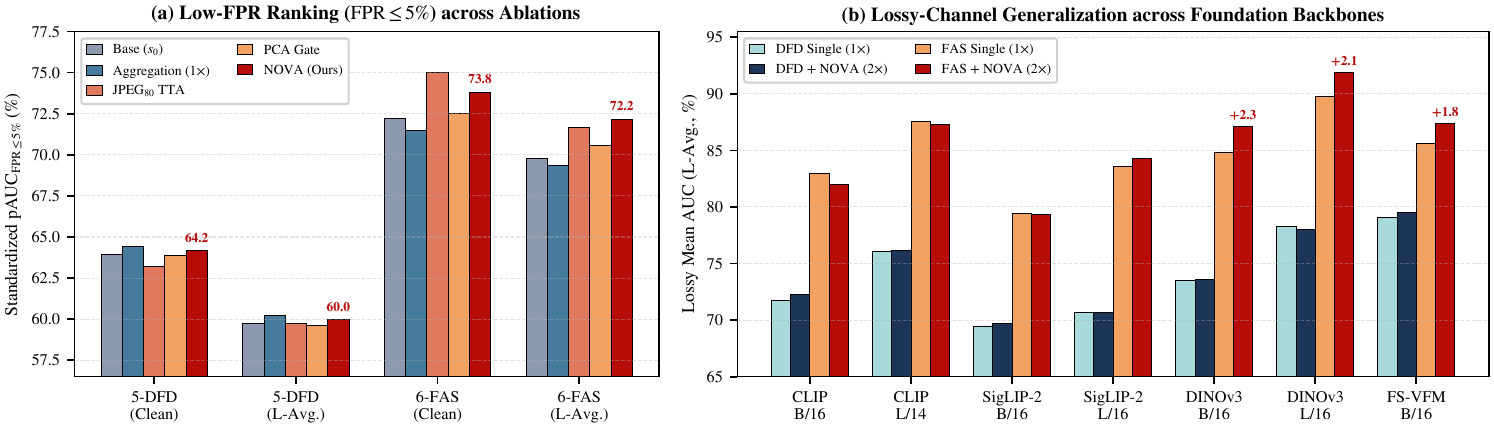}
    \vspace{-14pt}
    \caption{\textbf{Low-FPR ranking and cross-backbone generalization.} \textbf{(a)} Standardized partial AUC below a 5\% false positive rate across ablation variants on FS-VFM ViT-B/16. \textbf{(b)} Mean lossy-channel ROC AUC comparing single-view inference and \textbf{NOVA} across seven vision foundation backbones~\cite{radford2021clip,tschannen2025siglip2,simeoni2025dinov3,wang2025fsvfm}.}
    \label{fig:supp_backbones_pauc}
    \vspace{-4pt}
\end{figure*}

Table~\ref{tab:supp_per_dataset} expands the macro averages in Table~1 of the main paper into individual benchmark results, showing that \textbf{NOVA} improves robustness across diverse digital and physical test domains rather than relying on gains from a single dataset. Figure~\ref{fig:supp_heatmap} further visualizes the interaction between blind view routing and performance across all 110 dataset--condition pairs on FS-VFM. Without knowing the task or channel state at test time, the orthogonal observers keep clean and mildly compressed deepfake benchmarks on the detail-preserving flip route, while consistently directing noisy images and FAS benchmarks to the debiased JPEG probe where denoising is most beneficial.

Finally, Figure~\ref{fig:supp_backbones_pauc}(a) shows that these gains carry over to strict low false-positive rate (FPR) operating points, where \textbf{NOVA} preserves clean deepfake sensitivity while outperforming both single-view inference and unprojected feature gating on physical presentation attacks. Figure~\ref{fig:supp_backbones_pauc}(b) complements Table~4 by illustrating consistent lossy-channel improvements across model scales on self-supervised encoders such as \textbf{DINOv3} and \textbf{FS-VFM}.

{
}

\end{document}